\documentclass[]{fairmeta}
\usepackage{amsthm,amsmath,amssymb}
\usepackage{graphicx}
\usepackage{natbib}
\usepackage{subcaption}
\usepackage{algorithm,algorithmicx,algpseudocode}
\usepackage{multirow}
\usepackage{booktabs} 
\usepackage[table]{xcolor}

\newtheorem{theorem}{Theorem}[]

\newtheorem{remark1}[theorem]{Remark}

\title{PromptRoute: Routing Different Image Customization Tasks in a Unified Model via Simple Prompts}
\author{Shiwen Zhang}

\affiliation{StyleEMP.ai}

\code{\url{https://github.com/witcherofresearch/PromptRoute}}
\date{2026.09}

\begin{document}

\abstract{
We question whether there exist any conflicts when learning multi-reference subject-driven image generation and content-preserving style transfer given content reference and style reference within a unified model. The conclusion is no, and our PromptRoute's solution is simple: we attach "Compose the pictures" for multi-ref subject generation, and "Style Transfer the style of Figure 2 to Figure 1, and keep the content and characteristics of Figure 1." for content-preserving style transfer during training and inference. Such simple prompts distinguish the tasks and eliminate the confusion.
}
\maketitle

\section{Introduction}
Current state-of-the-art image generation models \citep{gpt4o,gpt5,gemini3pro,flux2024,flux-2-2025,h3image}, either open-sourced or close-sourced, are generally good at multi-subject image customization. This is quite obvious because training data for this task could be easily obtained. Given a real photo or screenshot from a real video, with object detectors  and Grounding SAM, one could crop out all salient subjects and then apply image editing models \citep{gpt4o,gemini3pro,fastimagic,zhang2024hyper,imagic,tan2024ominicontrol,zhang2023forgedit,zhang2025easycontrol} to alter their poses, angles, actions \citep{zhang2020knowledge,zhangv4d,zhang2022tfcnet,huang20204d}, lighting etc to avoid copy-paste problem. Overall, such data could be naturally produced and scaled up. However, for style transfer \citep{gatys2016image,gatys2016preserving,qwenstyle,h3restyle}, it is much harder to acquire high-quality data due to its definition of composing two tasks, content consistency and style fidelity, let alone it is naturally rare for the existence of content, style, target triplets \citep{zhang2025cdst}. 

In a unified image generation model, since multi-subject-driven image generation and content-preserving style transfer share the same structure \citep{dit, flux2024,esser2024scaling,adaln,vaswani2017attention,zhang2024vp,dosovitskiy2020image}, RoPE \citep{rope} and reference position (for example, how could the model understand whether a reference should be subject ref or style ref), it has been a question since  FLUX 1.0 \citep{flux2024} era that whether such two tasks conflict each other. Our experiments roughly demonstrate that overall answer is no, though there might be certain bias towards which task the model  is performing if no explicit prompt is given.

 The model was trained in September 2026 with   H100 GPUs provided by a venture capital.

\begin{figure}[!ht]
    \centering
     \includegraphics[width=1\linewidth]{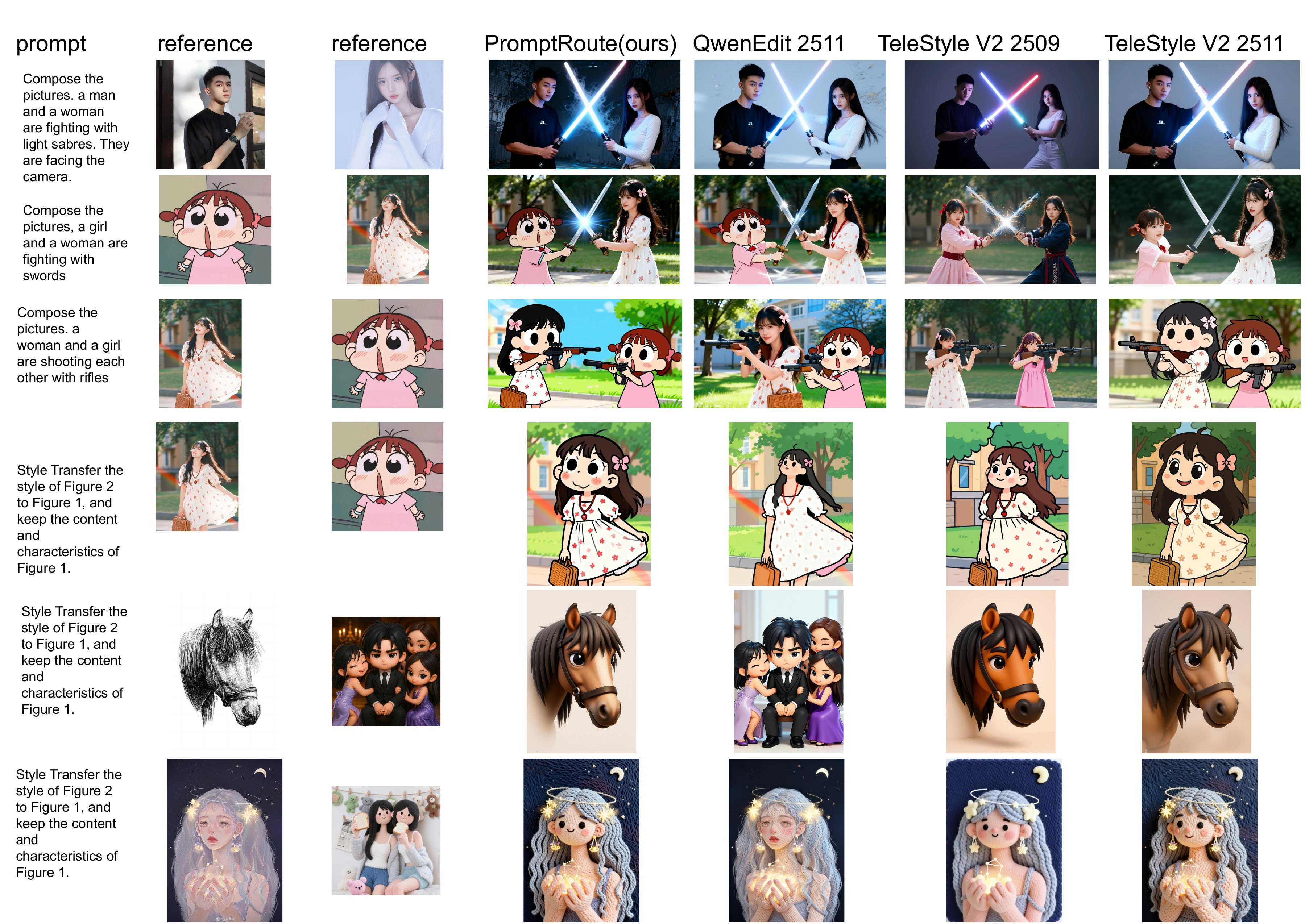}
    \captionsetup{type=figure}
    \captionof{figure}{ Comparing PromptRoute with QIE-2511, TeleStyle V2 2509 and 2511 on subject customization and style tranfer given multiple references.}
    \label{figure_promptroute}

\end{figure}

\section{PromptRoute}
Our method is very simple. Given these two tasks, we attached "Compose the pictures" to multi-ref subject customization, and "Style Transfer the style of Figure 2 to Figure 1, and keep the content and characteristics of Figure 1."  to content-preserving style transfer during training and inference. The model  could  automatically understand and route to the correct task given the prompt. 
The subject customization triplets are [ref1, ref2, target] and style transfer triplets are [content ref, style ref, target]. There are no specific designs here, just the prompts are different. The overall training dataset contains near 700k triplets.

However, we leave it as a feature to train the first reference as content ref and the second reference as style reference for style transfer task. This feature leads to some interesting  phenomenons shown in Figure \ref{figure_promptroute}.  For example, with a stylized image as reference for subject customization, different orders of inputs lead to different results. In addition, the default behavior of PromptRoute given empty prompt biases towards style transfer, due to higher ratio of style transfer training data than subject customization data.

The model is trained via Continual Learning \citep{styleccl,bengio2009curriculum,telestyle,qwenstyle,telestylev2} with rectified flow matching \citep{flowmatching,rectifiedflow}.
The optimizer is AdamW \citep{adam,adamw}, and the learning rate is 1e-4, with bf16 mixed precision training \citep{bf16}. The model \citep{lora} is trained with gradient checkpointing \citep{griewank2000algorithm}. We use DMD \citep{dmd2,phasedmd} during inference.

We compare PromptRoute with QIE-2511, TeleStyle V2 2509 and 2511 in Figure \ref{figure_promptroute}. Given multiple references, PromptRoute could understand which task it is from simple prompts.  Compared with the base model QIE-2511, PromptRoute is significantly better at style transfer while on par with it on subject customization. TeleStyle V2 2509 has no multi-subject customization capability though it performs very well on general image editing \citep{telestylev2} with DMD \citep{dmd2,phasedmd}. We could also observe certain degradation of subject consistency on TeleStyle V2 2511 compared with QIE-2511.

\begin{figure*}[t]
  \centering
  \includegraphics[width=1\linewidth]{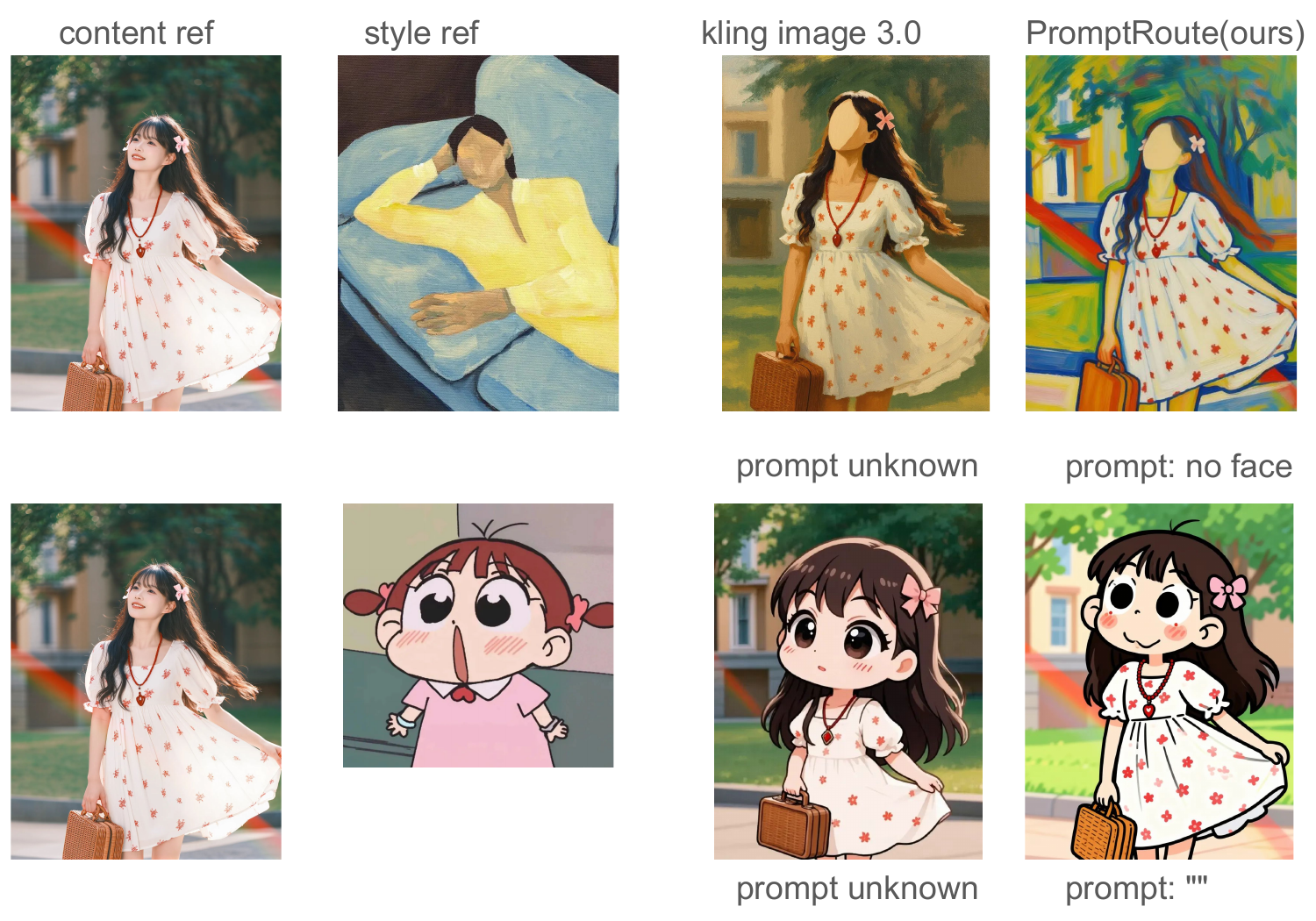}
  \caption{Comparing Kling Image 3.0 Omni with PromptRoute. Test Cases are directly copied from official Kling Image 3.0 Doc.}
  \vspace{-0.2cm}
  \label{figure_cmp}
\end{figure*}

We also compare PromptRoute with Kling Image 3.0 in Figure \ref{figure_cmp}. With flexible inputs to PromptRoute, its performance could be further boosted. The tested references are from Kling Image 3.0 Omni official documents.

\section{Conclusion}
We answer whether style transfer and subject customization conflict each other given multiple references. The answer is usually negative when the task prompts are provided during training and inference..

{
\bibliographystyle{ieee}
\bibliography{paper}
}
\end{document}